\documentclass{article} % For LaTeX2e
\usepackage{iclr2027_conference,times}

\usepackage{amsmath,amsfonts,bm}

\def\eqref#1{equation~\ref{#1}}
\def\1{\bm{1}}

\DeclareMathAlphabet{\mathsfit}{\encodingdefault}{\sfdefault}{m}{sl}
\SetMathAlphabet{\mathsfit}{bold}{\encodingdefault}{\sfdefault}{bx}{n}

\usepackage{booktabs}
\usepackage{xcolor}
\usepackage{hyperref}
\usepackage{graphicx}
\usepackage{tabularx}
\usepackage{placeins}
\usepackage{float}
\usepackage{url}
\usepackage[all]{nowidow}
\title{ProcEvo: Self-Evolving Multi-Agent Orchestration via Process-Guided Attribution}

\author{Mingyu Li$^{1}$ \quad Zhi Zheng$^{2,}$\thanks{Corresponding authors.} \quad Hongzuo Shi$^{1}$ \quad Xiaoguang Wu$^{1}$ \quad Hui Xiong$^{3,4,}$\footnotemark[1]\\[3pt]
\small$^{1}$University of Science and Technology of China\\
\small$^{2}$State Key Laboratory of Cognitive Intelligence, University of Science and Technology of China\\
\small$^{3}$Thrust of Artificial Intelligence,\\
\small\phantom{$^{3}$}The Hong Kong University of Science and Technology (Guangzhou)\\
\small$^{4}$Department of Computer Science and Engineering,\\
\small\phantom{$^{4}$}The Hong Kong University of Science and Technology, Hong Kong SAR, China\\[2pt]
\small\texttt{mingyuli@mail.ustc.edu.cn} \quad \texttt{zhengzhi97@ustc.edu.cn}\\
\small\texttt{shihz@mail.ustc.edu.cn} \quad \texttt{wxg1500@mail.ustc.edu.cn} \quad \texttt{xionghui@ust.hk}
}

\iclrfinalcopy % Uncomment for camera-ready version, but NOT for submission.
\begin{document}

\maketitle

\begin{abstract}
LLM-based multi-agent systems increasingly rely on learnable orchestration
to coordinate specialized agents for complex tasks. Self-evolving
orchestration further seeks to improve the orchestration policy from
accumulated execution experience, making effective credit assignment over
past trajectories critical. However, a single task- or trajectory-level
outcome cannot distinguish the heterogeneous effects of individual agent
transitions: the same execution may contain useful, redundant, and harmful
transitions. Inspecting local state changes provides finer-grained information,
but a state change alone does not reveal whether a transition constitutes
meaningful progress, since repetition or unsupported reasoning may also
alter the execution state. Therefore, we propose \textbf{ProcEvo}, a framework for self-evolving multi-agent orchestration that performs
transition-level process attribution. ProcEvo first compares the task states
before and after each agent invocation to estimate its local effect. It then
uses an external LLM to extract evidence for a checklist instantiated
with the task, applying relevance, consistency, support, and advancement
to assess the evidence. The resulting process evidence is converted into
transition-level process credit and combined with terminal supervision
to optimize the learnable orchestrator.
Across evaluated subsets of MMLU-Pro, GSM-Hard, and GPQA Main,
ProcEvo achieves an average accuracy of \textbf{72.76\%},
compared with \textbf{67.47\%} for the highest-averaging
competing baseline. Component ablations and process-level
analyses further highlight the distinct roles of
progress estimation by comparing task states and
checklist verification. Our code is available at
\url{https://github.com/LI-MAX72/ProcEvo}.
\end{abstract}

\section{Introduction}

Large language models (LLMs) have enabled multi-agent systems to solve
complex tasks by coordinating agents with complementary roles and
capabilities. Early systems mainly relied on manually designed collaboration
protocols. Recent studies increasingly treat agent orchestration as an adaptive
component that can be optimized through workflow search, routing, and
reinforcement learning~\citep{zhuge2024gptswarm,zhang2025aflow,zhang2025maas,yue2025masrouter,dang2025evolving,ke2026masorchestra}.
Building on this trend, self-evolving orchestration seeks to improve
collaboration policies from accumulated execution experience. This direction
is related to recursive self-improvement (RSI), which examines how AI systems
turn their own experience and evaluation feedback into persistent improvements
in behavior or, in more general settings, in the mechanisms that generate
subsequent improvements~\citep{chen2026rsi_survey,zhang2026hyperagents}.
In multi-agent orchestration, the improvement target is more specific: the
orchestrator uses traces generated by its current agent-selection policy
to inform future orchestration decisions.

Prior work has optimized collaboration graphs and workflows, learned
adaptive routing policies, and developed process-level evaluation of
intermediate decisions~\citep{zhuge2024gptswarm,zhang2025aflow,
yue2025masrouter,dang2025evolving,xi2026agentprm,cheng2026graphgpo}.
These advances provide complementary tools for designing, adapting,
and assessing multi-agent collaboration.

\begin{figure*}[t]
    \centering
    \includegraphics[width=\textwidth]{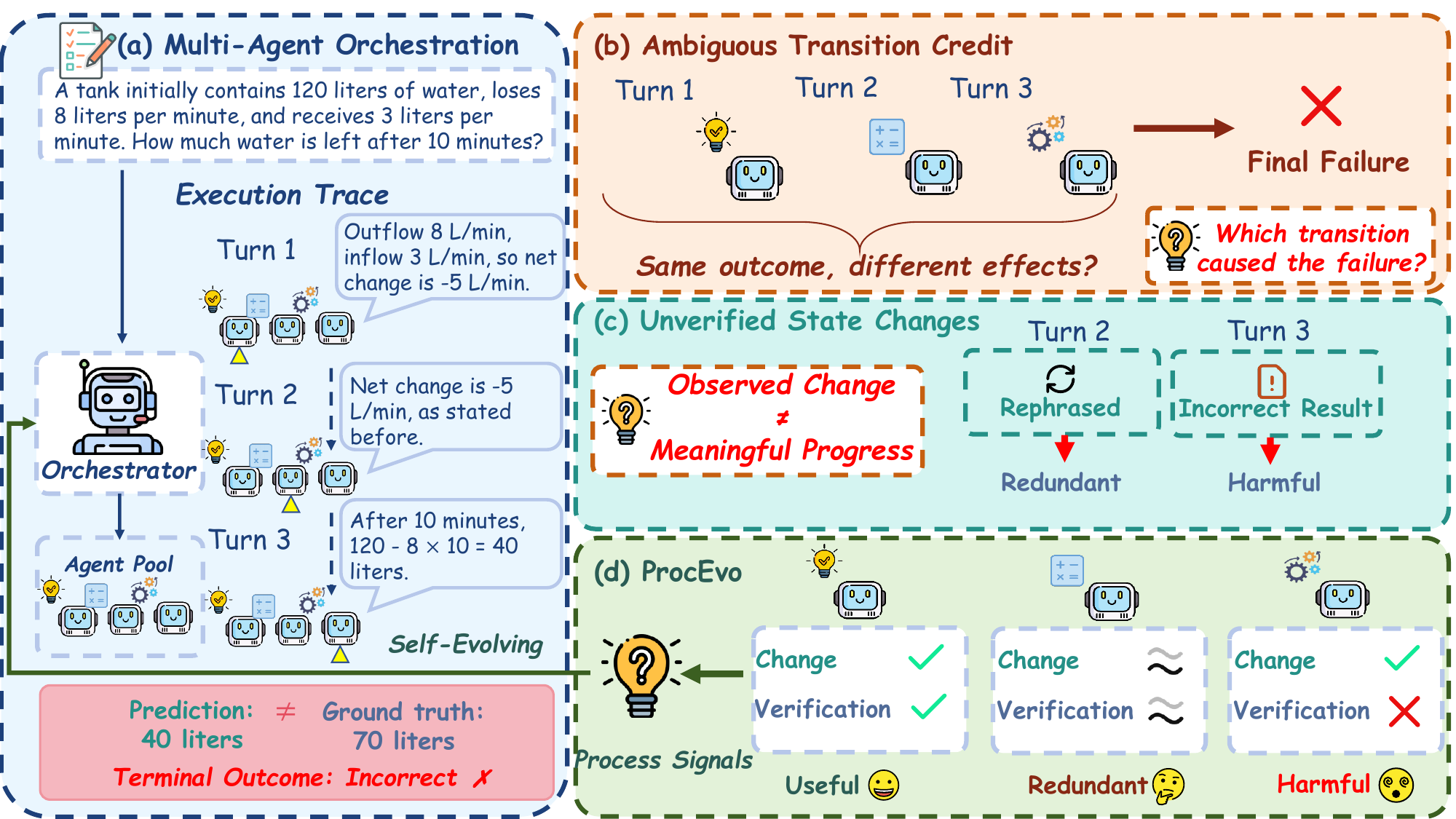}
    \caption{\textbf{From ambiguous transition effects to process-guided
    self-evolution in multi-agent orchestration.}
    (a) An orchestrator selects agents from an agent pool as the task state
    evolves, producing an execution trace with useful, redundant, and harmful
    transitions.
    (b) A single terminal failure does not reveal the contribution of each
    orchestration decision.
    (c) Observed state changes are insufficient to establish meaningful
    progress: rephrasing existing information is redundant, while introducing
    an incorrect result can harm the evolving solution.
    (d) ProcEvo evaluates individual transitions through state changes and
    checklist-based verification, then uses the resulting process feedback
    to improve the orchestrator for subsequent executions.}
    \label{fig:intro}
\end{figure*}

Nevertheless, closing this policy-level self-improvement loop requires
reliable feedback on how individual orchestration decisions contribute
to the evolving task-solving process.
Figure~\ref{fig:intro}(a) illustrates this issue with a simple multi-agent
reasoning example.
At each turn, the orchestrator selects an agent from
the available agent pool according to the current task state. The first
invocation correctly derives a net flow of $-5$~L/min, the second merely
restates the same intermediate result, and the third ignores the inflow
term and produces an incorrect final answer. Although the execution
eventually fails, the selected agent transitions have different effects
on the evolving solution: the first is useful, the second is redundant,
and the third is harmful. As shown in Figure~\ref{fig:intro}(b), coarse
outcome supervision collapses these heterogeneous effects into the same
terminal failure. The final outcome reveals that the execution was
unsuccessful, but not which orchestration decisions advanced the solution,
merely repeated existing information, or damaged it. This motivates the
first challenge: \emph{how can heterogeneous transition effects be
distinguished within an execution that receives only coarse outcome
supervision?}

A natural way to obtain more local information is to inspect how the task
state changes after each agent invocation. Comparing consecutive task
states provides evidence of how a selected agent alters the current
solution, but an observed change alone does not establish meaningful
progress. Figure~\ref{fig:intro}(c) highlights this limitation using
the same execution trace. The second transition rephrases an already
established result and is therefore redundant, whereas the third
introduces a new result but is harmful because its derivation ignores
a task condition. Both transitions modify the execution state, yet
neither advances the solution. More generally, repetition, reformulation,
unsupported reasoning, and inconsistent claims may all produce observable
changes without reliably advancing the solution. This motivates the
second challenge: \emph{how can we determine whether an observed state
change constitutes meaningful progress rather than merely altering the
execution state?}

To address these challenges, we propose \textbf{ProcEvo}, a framework for self-evolving multi-agent orchestration. ProcEvo assigns credit
to each agent transition using two complementary forms of process evidence.
First, it compares the task states before and after an agent invocation
to estimate the change in solution quality. Second, an
external LLM extracts structured evidence for a checklist instantiated
with the task.
Relevance, consistency, support, and advancement guide
the assessment of whether new evidence advances a task requirement.
As illustrated in Figure~\ref{fig:intro}(d), these complementary
evaluations help distinguish useful contributions from redundant or
harmful changes within the same execution trace.

The resulting process evidence is combined with terminal supervision to
optimize the orchestrator, forming a self-evolution loop.
In this way, ProcEvo turns intermediate execution information into
reusable learning experience: the orchestrator learns not only from
whether an execution eventually succeeds or fails, but also from how
the solution evolves across agent invocations.

Across evaluated subsets of MMLU-Pro, GSM-Hard, and GPQA Main,
ProcEvo achieves mean accuracies of 80.29\%, 77.20\%, and 60.80\%,
respectively, yielding a three-benchmark average of 72.76\%,
approximately 5.3 percentage points above the highest-averaging baseline.
Ablations on GSM-Hard show gains from each process-supervision
component, and process analyses highlight their distinct
roles in transition attribution.

Our main contributions are summarized as follows:
\begin{itemize}
    \item We identify two limitations in learning from multi-agent execution
    traces: coarse outcome supervision cannot distinguish heterogeneous
    transition effects, while observed state changes alone do not determine
    whether those effects constitute meaningful progress.

    \item We evaluate transitions by comparing task states before and after each agent invocation and incorporating historical progress to distinguish recovery from improvements over the best state reached so far.

    \item We introduce checklist-based evidence verification
that tracks support for task requirements across agent
invocations and assigns progress credit when accumulated
evidence matures.

    \item We integrate transition-level process credit with terminal
    supervision to optimize a learnable orchestrator. We evaluate ProcEvo on
    three complementary reasoning benchmarks and use component ablations
    and process analyses to assess its components.
\end{itemize}

\section{Related Work}

\subsection{Self-Evolving Multi-Agent Orchestration}

LLM-based multi-agent systems increasingly automate collaboration
structures and agent selection. GPTSwarm, AFlow, and MaAS search over
graphs or workflows~\citep{zhuge2024gptswarm,zhang2025aflow,zhang2025maas},
whereas MasRouter and Puppeteer adapt routing or sequential agent
selection~\citep{yue2025masrouter,dang2025evolving}. AOrchestra creates
task-specific sub-agents, while MAS-Orchestra trains a holistic
orchestration policy~\citep{ruan2026aorchestra,ke2026masorchestra}.

Dynamic routing also supports domain-specific workflows. For example,
MALMAS selects a subset of agents at each iteration of tabular feature
generation and uses stored feedback to guide later iterations~\citep{dong2026malmas}.

Interaction history can inform future decisions in several ways.
In BiLPR, a simulated student's performance guides the teacher agent's
next exercise recommendation~\citep{chen2026bilpr}. For longer-term memory,
AtomMem extracts atomic facts from interactions for later retrieval~\citep{yao2026atommem}.
ProcEvo uses this history to measure progress across successive agent invocations.

Self-evolving systems also differ in what is updated.
CoMAS improves
participating agents using interaction rewards, whereas COLLATOR assigns
counterfactual credit to edits of an executable orchestration
specification~\citep{xue2026comas,chen2026collator}. ProcEvo updates a
sequential agent-selection policy using feedback tied to the observed
effect of each invocation on the evolving shared task state.

\subsection{Process-Level Credit Assignment and Checklist-Based Evaluation}

In multi-hop question answering, STRIDE separates strategic planning, dynamic control, and grounded execution to coordinate dependent reasoning steps~\citep{chen2026stride}.
When a controller learns from such sequences, a key challenge is to assign credit to individual decisions.
Process supervision offers intermediate feedback beyond terminal outcomes.
Step verifiers and AgentPRM assess reasoning steps or agent actions
~\citep{lightman2024verify,xi2026agentprm}. AgenTracer localizes failures,
while RewardFlow and GraphGPO assign state- or edge-level credit
~\citep{zhang2026agentracer,feng2026rewardflow,cheng2026graphgpo}.

In multi-agent settings, MASPRM scores partial transcripts for
inference-time search~\citep{yazdani2025masprm}, while Orch-RM learns
orchestration-level preferences for reward-guided orchestrator
training~\citep{tsang2026orchrm}. LLM judges and checklists assess
generated outputs~\citep{zheng2023llmjudge,cook2024tick,viswanathan2025checklists}.
In sequential agent selection, two challenges must be addressed together:
a shared terminal outcome obscures individual contributions, while an
apparent state change may be redundant or unsupported. ProcEvo assesses
each invocation's effect and verifies task-specific evidence before
using that feedback to update the selection policy.

\section{Method}
\label{sec:method}

\subsection{Overview of ProcEvo}

\begin{figure*}[t]
    \centering
    \includegraphics[width=\textwidth]{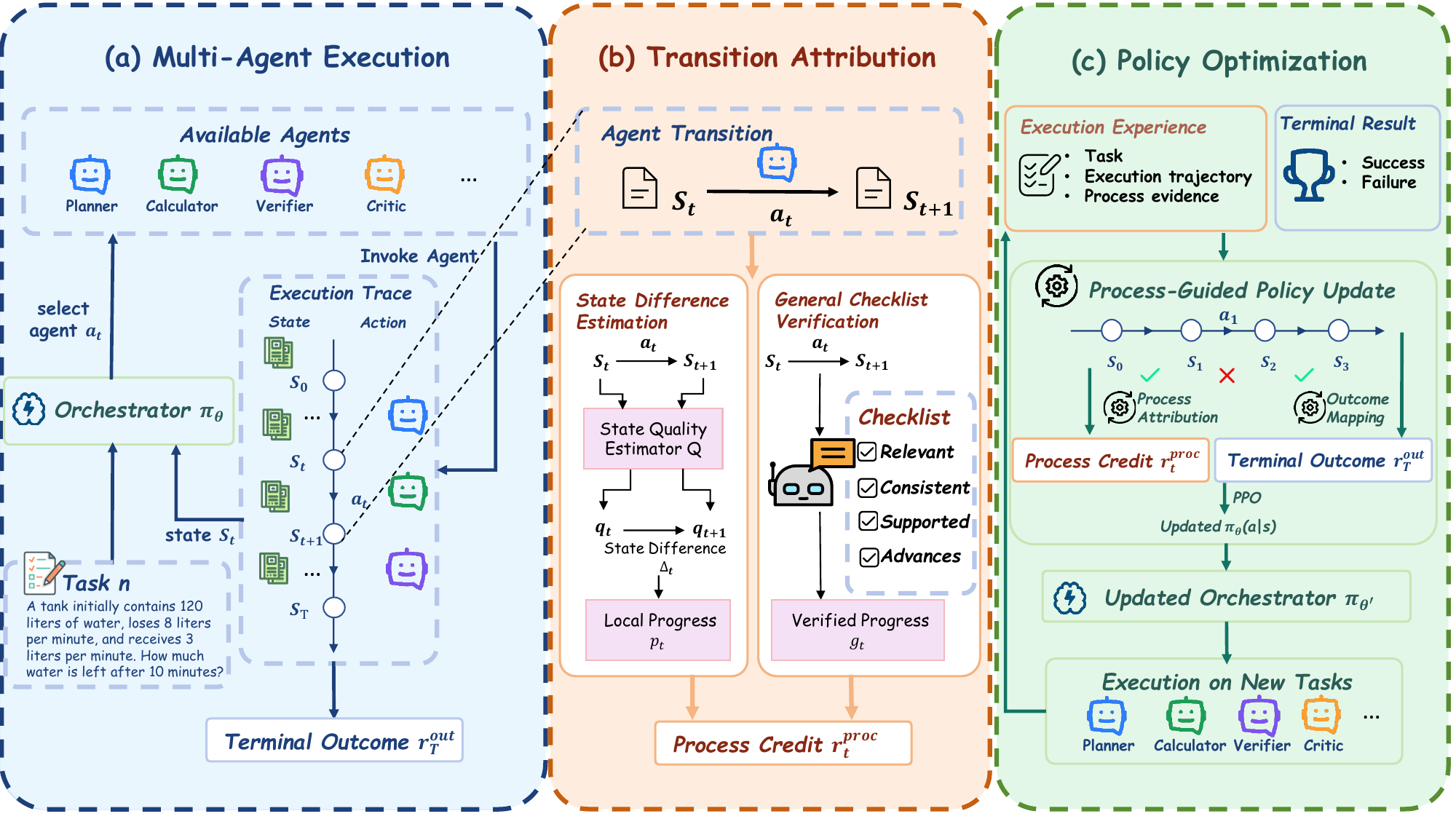}
    \caption{\textbf{Method overview of ProcEvo.}
    (a) A learnable orchestrator selects agents according to the evolving
    task state, forming a multi-agent trajectory and a terminal outcome.
    The displayed agent roles are illustrative; the experimental pool
    is detailed in Appendix~\ref{app:agent_configuration} and
    Table~\ref{tab:agent_pool}.
    (b) State-difference estimation and checklist verification evaluate
    individual transitions and produce process credit.
    (c) PPO uses process credit and terminal feedback to optimize the
    orchestrator, which is reused on subsequent tasks to form a self-evolving
    learning loop.}
    \label{fig:method}
\end{figure*}

ProcEvo is a framework for self-evolving multi-agent orchestration that
performs process-guided attribution over individual agent transitions.
Unlike trajectory-level optimization with coarse outcome feedback,
ProcEvo converts observed changes in solution quality and evidence for task
requirements into process credit for orchestrator optimization. As illustrated in
Figure~\ref{fig:method}, ProcEvo consists of three stages:
multi-agent execution, transition-level process attribution, and
orchestrator optimization.

During execution, a learnable orchestrator selects agents from an
available pool according to the evolving task state, producing an
execution trajectory and a terminal outcome. ProcEvo then evaluates
individual transitions through state-progress estimation and checklist
verification, and combines the resulting process signals with terminal
feedback to optimize the orchestrator. The updated policy is reused on
new tasks, forming a self-evolving orchestration loop.

\subsection{Orchestration Formulation}
\label{sec:orchestration_formulation}

Existing orchestration methods often optimize agent selection from final
task outcomes, which provides limited feedback for individual decisions.
ProcEvo therefore models each agent invocation as a transition whose
contribution can be explicitly evaluated.

Given a task $x$, the system maintains a task state $s_t$ containing
the task specification and accumulated execution context. A learnable
orchestrator $\pi_\theta$ selects an agent from the available pool:
\begin{equation}
a_t \sim \pi_\theta(a \mid s_t).
\end{equation}
The orchestrator selects the agent, while the agent determines how to
act on the current task state. For example, a Reasoning agent may propose
a solution and a Python agent may execute a calculation to check it.
The output of the selected agent becomes part of the context available
to subsequent agents. We write this update as
\begin{equation}
s_t \xrightarrow{a_t} s_{t+1}.
\end{equation}
Each invocation defines a transition $e_t=(s_t,a_t,s_{t+1})$. Repeated
invocations form a trajectory $\tau=(s_0,a_0,s_1,\ldots,s_T)$ with a
terminal task outcome. The same agent can appear more than once in
$\tau$. A first invocation may establish a result, while a later one
merely repeats it. ProcEvo assigns credit to each invocation in the
context in which the orchestrator selected it.

\subsection{Process-Guided Transition Attribution}
\label{sec:transition_attribution}

Process attribution assigns credit to each transition for progress observed
within the execution trace. ProcEvo evaluates this progress using two complementary
signals: state progress measures whether an agent invocation changes the
task state toward a better solution, while checklist verification determines
whether the observed change is supported by task-relevant evidence.
These two signals address different failure modes of transition evaluation:
state-based signals may reward unsupported changes, whereas evidence-based
verification alone may overlook useful intermediate improvements before
sufficient evidence is accumulated.

\paragraph{State Progress.}
ProcEvo first estimates local progress
by comparing the task states before and after the transition. A frozen
pretrained reward model scores each state using the task specification and
accumulated execution context. Let $q_t$ denote the resulting normalized
quality score of state $s_t$. For transition $e_t=(s_t,a_t,s_{t+1})$, the
raw state difference is
\begin{equation}
\Delta_t^{\mathrm{raw}}=q_{t+1}-q_t.
\end{equation}
A positive value indicates an estimated quality improvement, whereas
a negative value indicates deterioration. To reduce sensitivity to
evaluator noise, we apply a small deadband to obtain $\Delta_t$,
as detailed in Appendix~\ref{app:state_quality}.

An increase relative to the immediately preceding state need not indicate
new progress: after a poor transition, the system may merely recover a
quality level reached earlier. We therefore distinguish local recovery from
surpassing the best state reached so far. The best quality attained before $a_t$ is
\begin{equation}
q^{*}_{\leq t}=\max_{0\leq j\leq t}q_j.
\end{equation}
Consider two transitions with the same increase in quality. One restores
a solution after a mistaken revision, while the other improves on the
best solution so far. The local difference is identical in both cases.
We use the historical maximum to distinguish them in the state-progress
signal:
\begin{equation}
p_t=
[\Delta_t]_+
-\alpha[-\Delta_t]_+
+\beta[q_{t+1}-q^{*}_{\leq t}-\delta]_+,
\label{eq:local_progress}
\end{equation}
where $[\cdot]_+=\max(\cdot,0)$, $\alpha$ controls the penalty for
state deterioration, and the final term rewards improvements beyond the
previously observed best state with margin $\delta$.

Only the second transition can earn the additional bonus. For
instance, if the earlier peak was $0.7$, a change from $0.6$ to $0.7$
earns no bonus. A change from $0.7$ to $0.8$ exceeds the same peak by
$0.1$ and earns a bonus of $\beta(0.1-\delta)$ for $\delta<0.1$.

\paragraph{Checklist Verification.}
State changes do not always correspond to valid progress: a transition may
rephrase existing information or introduce unsupported results. ProcEvo
therefore complements state progress with checklist-based verification.

Before execution, ProcEvo instantiates a fixed checklist template
with the task specification, or uses a checklist provided with the task:
\begin{equation}
\mathcal{C}=\{(c_i,w_i)\}_{i=1}^{K},
\end{equation}
where $c_i$ denotes a requirement and $w_i$ its importance weight.
The default template covers task completion, constraints, answer support,
and output format. The checklist does not use the gold answer or later
trajectory information. Four criteria---\emph{relevance},
\emph{consistency}, \emph{support}, and \emph{advancement}---guide
the assessment of new evidence against these requirements.

For each evaluated transition, an external LLM extracts structured evidence,
including new claims, changes to the candidate answer, and supporting
information. A deterministic reducer accumulates this evidence and updates
checklist-item maturity as TENTATIVE, SUPPORTED, or VERIFIED\@. A newly
asserted proposition cannot verify itself through repetition or
self-assertion; verification requires qualifying evidence, such as a
trusted tool result or independent support from a later transition.
The reducer also accounts for conflicting or invalidated evidence,
allowing maturity to decrease when previously established support is
undermined. In this process, the LLM identifies evidence, while the reducer
determines its contribution to checklist progress.

Let $m_{i,t}$ encode the maturity of item $c_i$ after step $t$,
and let $\mathcal{I}_{\mathrm{credit}}$ denote the items eligible for
verified-progress credit. The \texttt{task\_answer} item does not receive process credit;
its correctness is evaluated through terminal supervision. The checklist
potential is
\begin{equation}
\Phi_t=\sum_{i\in\mathcal{I}_{\mathrm{credit}}}w_i m_{i,t},
\label{eq:checklist_potential}
\end{equation}
and the positive increase in potential provides checklist-based credit:
\begin{equation}
g_t=[\Phi_{t+1}-\Phi_t]_+.
\label{eq:verified_progress}
\end{equation}

Credit is assigned to the transition that increases accumulated evidence
maturity. Repeating unchanged information produces no additional credit,
whereas a later invocation can earn credit by establishing support for
an earlier claim. Because $g_t$ is nonnegative, only net increases in checklist
potential receive positive credit; regressions are not directly penalized
by this signal. Negative
state progress captures local deterioration, while terminal feedback
supervises final correctness. A trajectory-level budget calibrates $g_t$
to $\tilde g_t$; evidence rules and calibration appear in
Appendix~\ref{app:checklist_details}.

\subsection{Orchestrator Optimization}
\label{sec:process_optimization}

ProcEvo integrates both transition-level signals with terminal feedback
to optimize the orchestrator. Sparse, evidence-grounded checklist gains
enter as bounded step rewards; denser but noisier state progress enters
as a trajectory-calibrated auxiliary advantage.
Checklist gains mark the step at which evidence supports a requirement,
making them suitable for direct local reward. State progress offers
feedback before evidence is complete, but may also favor plausible yet
unsupported changes. We therefore calibrate it against trajectory
performance and use it to adjust relative policy preferences, reserving
terminal feedback for final correctness.

Let $r_t^{\mathrm{out}}$ be zero at non-terminal transitions and contain
the task outcome at the end of the trajectory. The reward used to compute
the reward-derived advantage is
\begin{equation}
r_t = r_t^{\mathrm{out}} + \lambda_v \tilde g_t,
\label{eq:integrated_reward}
\end{equation}
where $\lambda_v$ scales the calibrated checklist contribution.

The ungated state-progress signal $p_t$ combines the local quality change after the
deadband with a bonus for surpassing the previous best state, as in Eq.~\ref{eq:local_progress}.
The positive gate in Eq.~\ref{eq:trajectory_progress_gate} scales $p_t$ according to relative
trajectory performance, using step rewards, terminal outcomes, and trajectory length.
The resulting $\tilde p_t$ preserves the sign of $p_t$ before batch standardization.

The PPO advantage combines this signal with the GAE advantage computed
from Eq.~\ref{eq:integrated_reward}:
\begin{equation}
A_t^{\mathrm{ProcEvo}}
=
\mathcal{N}(A_t^{\mathrm{GAE}})
+
\lambda_p \mathcal{N}(\tilde p_t),
\label{eq:combined_advantage}
\end{equation}
where $\mathcal{N}$ denotes batch-wise standardization of each signal
and $\lambda_p$ controls the state-progress contribution. The combined
advantage guides the PPO update of the orchestrator: checklist verification
contributes through step rewards, and state progress guides the relative preference
for agent selections. Terminal feedback informs both GAE and
trajectory-relative calibration.

ProcEvo uses PPO~\citep{schulman2017ppo} to optimize only the learnable
orchestrator; the state-quality evaluator, external evidence extractor,
and deterministic checklist reducer remain fixed. The calibration
and advantage construction, including their coefficients, are detailed
in Appendices~\ref{app:reward_composition},~\ref{app:auxiliary_advantage},
and~\ref{app:optimization}.

\section{Experiments}

\subsection{Experimental Setup}

We evaluate ProcEvo on three reasoning benchmarks:
MMLU-Pro~\citep{wang2024mmlupro}, GSM-Hard~\citep{gao2023pal},
and GPQA Main~\citep{rein2024gpqa}, covering broad knowledge,
numerical reasoning, and expert-level scientific questions.
We compare ProcEvo with representative baselines spanning
single-agent reasoning, iterative refinement, static and evolving
multi-agent systems, and adaptive orchestration, including
Single Agent, Self-Refine~\citep{madaan2023selfrefine},
MacNet~\citep{qian2025macnet}, EvoAgent~\citep{yuan2025evoagent},
Puppeteer~\citep{dang2025evolving}, and
AOrchestra~\citep{ruan2026aorchestra}.
All methods use GPT-4.1-mini for task-executing agents and are
evaluated on identical instances with the same answer-scoring rules.
We report mean accuracy and standard deviation over five independent
runs; process diagnostics use logged transitions from the analyzed
ProcEvo run. Detailed benchmark descriptions, baseline configurations,
and implementation details are provided in
Appendix~\ref{app:experimental_details}.

\subsection{Main Results}

\begin{table}[H]
\centering
\caption{Main results on three reasoning benchmarks. Results are mean
accuracy (\%) $\pm$ standard deviation over five independent
runs. Avg.\ is computed from unrounded benchmark means.
$\dagger$ indicates $p<0.05$ against both Puppeteer and AOrchestra
(two-sided Welch's $t$-tests).}
\label{tab:main_results}
\small
\setlength{\tabcolsep}{4pt}
\begin{tabularx}{\textwidth}{@{}l>{\raggedright\arraybackslash}Xcccc@{}}
\toprule
Method & Paradigm & MMLU-Pro & GSM-Hard & GPQA Main & Avg. \\
\midrule
Single Agent & Single-agent
& $73.71 \pm 1.63$ & $60.00 \pm 1.22$
& $55.00 \pm 2.55$ & 62.90 \\

Self-Refine & Self-refinement
& $79.43 \pm 1.63$ & $63.00 \pm 1.22$
& $50.20 \pm 1.30$ & 64.21 \\

\midrule
MacNet & Static MAS
& $65.43 \pm 1.20$ & $58.00 \pm 2.35$
& $52.40 \pm 1.67$ & 58.61 \\

EvoAgent & Evolving MAS
& $76.57 \pm 1.63$ & $66.60 \pm 1.34$
& $50.20 \pm 1.48$ & 64.46 \\

\midrule
Puppeteer & RL orchestration
& $78.29 \pm 1.20$ & $64.00 \pm 0.71$
& $56.80 \pm 1.92$ & 66.36 \\

AOrchestra & Dynamic orchestration
& $78.00 \pm 0.78$ & $70.60 \pm 1.95$
& $53.80 \pm 1.30$ & 67.47 \\

ProcEvo & Process-guided orchestration
& $\mathbf{80.29 \pm 1.57}$
& $\mathbf{77.20 \pm 0.84}$\textsuperscript{$\dagger$}
& $\mathbf{60.80 \pm 0.84}$\textsuperscript{$\dagger$}
& $\mathbf{72.76}$ \\
\bottomrule
\end{tabularx}
\end{table}

Table~\ref{tab:main_results} reports the accuracy achieved by different methods
on three reasoning benchmarks over five independent runs. ProcEvo achieves the highest accuracy on all three benchmarks, improving
the average accuracy to 72.76\%, compared with 67.47\% for AOrchestra
and 66.36\% for Puppeteer. Relative to the Single Agent baseline,
ProcEvo improves the average accuracy from 62.90\% to 72.76\%.
The largest improvement is observed on GSM-Hard, where ProcEvo reaches
77.20\%, outperforming AOrchestra and Puppeteer by 6.60 and 13.20
percentage points, respectively. This suggests that transition-level process feedback
may be beneficial for tasks involving successive
reasoning and verification steps. On GPQA Main, ProcEvo also improves mean accuracy,
reaching 60.80\% compared with 56.80\% for Puppeteer and 53.80\% for
AOrchestra. The margin is smaller on MMLU-Pro, where ProcEvo reaches
80.29\%, Puppeteer 78.29\%, and AOrchestra 78.00\%.

We further perform two-sided Welch's $t$-tests over five independent runs.
ProcEvo achieves statistically significant improvements on GSM-Hard and
GPQA Main against all compared baselines. On MMLU-Pro, ProcEvo also
significantly outperforms AOrchestra and several other baselines, while
the differences from Puppeteer and Self-Refine do not reach significance. Full per-benchmark $p$-values are provided in
Appendix~\ref{app:statistical_significance}.

\subsection{Ablation Study}

We examine the two process-supervision components on GSM-Hard using
a $2\times2$ ablation. All variants share the same task instances,
agent configurations, and optimization settings, differing only
in whether state-progress and checklist-derived supervision are enabled.

\begin{table}[!htbp]
\centering
\caption{Ablation of the two process-supervision components on GSM-Hard.
Results are mean accuracy (\%) $\pm$ standard deviation over five independent
runs. $\dagger$ indicates statistically significant differences from
ProcEvo ($p<0.05$, two-sided Welch's $t$-test over five independent runs).}
\label{tab:ablation}

\small
\setlength{\tabcolsep}{5pt}
\begin{tabular}{lccc}
\toprule
Variant & State Progress & Checklist Verification & Accuracy \\
\midrule
ProcEvo
& Yes & Yes & $\mathbf{77.20 \pm 0.84}$ \\

w/o State Progress
& No & Yes & $71.80 \pm 3.90$\textsuperscript{$\dagger$} \\

w/o Checklist Verification
& Yes & No & $70.40 \pm 2.07$\textsuperscript{$\dagger$} \\

w/o Both Components
& No & No & $68.60 \pm 0.55$\textsuperscript{$\dagger$} \\
\bottomrule
\end{tabular}
\end{table}

Table~\ref{tab:ablation} shows that removing either process-supervision
component decreases performance. Removing checklist verification reduces
accuracy from 77.20\% to 70.40\%, while removing state progress results
in 71.80\%. Removing both components further decreases accuracy to 68.60\%.
These results indicate that state-progress estimation and checklist
verification provide complementary supervision signals. Two-sided Welch's
$t$-tests over five independent runs confirm that ProcEvo significantly
outperforms all ablated variants ($p<0.05$); detailed results are provided
in Appendix~\ref{app:ablation_significance}.

Among the single-component variants, removing state progress produces
greater run-to-run variability than removing checklist verification.
The full model achieves the highest accuracy and is less variable than
either single-component variant.

We further examine two design choices within the full model
(Table~\ref{tab:gating_evaluator_ablation}, Appendix~\ref{app:auxiliary_advantage}).
We train each variant three times on GSM-Hard and compare its mean
accuracy with the five-run mean of 77.20\% for ProcEvo.
The gate gives greater weight to state progress on trajectories that
perform well relative to others sampled for the same question. Removing
it preserves the local progress estimate at each step but eliminates
this distinction between trajectories.
Accuracy falls by 4.53 percentage points to 72.67\%.

The second variant changes the source of checklist evidence while
keeping the rules for assigning credit fixed. We retrain ProcEvo with
GPT-4.1-mini in place of DeepSeek-V3.2 for evidence extraction.
The evaluator and executing agents thus share the same backbone. With this change, accuracy
reaches 75.67\%, 1.53 percentage points below the full model and 7.07
points above the variant trained with terminal supervision alone.

\begin{figure}[t]
    \centering
    \includegraphics[width=\linewidth]{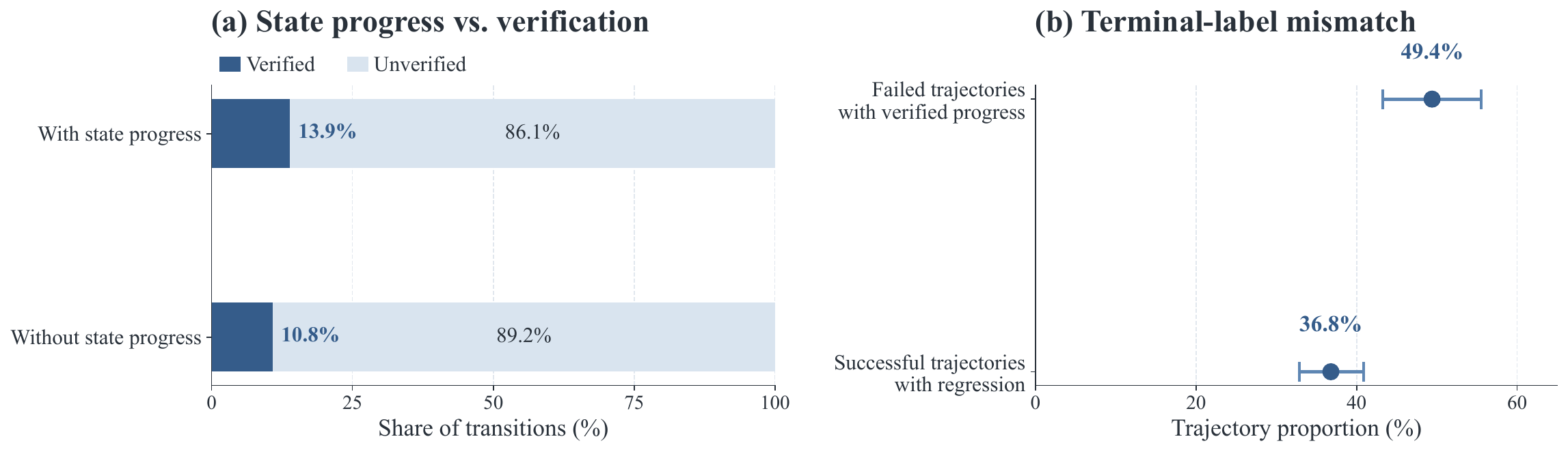}
    \caption{Summary of transition-level process credit.
    \textbf{(a)} State progress and checklist verification are not equivalent.
    \textbf{(b)} Terminal outcomes obscure heterogeneous local process quality.
    Error bars denote 95\% Wilson confidence intervals.}
    \label{fig:credit_analysis}
\end{figure}
\subsection{Process-Level Credit Analysis}

We examine 3,723 agent transitions from the logged run
(Figure~\ref{fig:credit_analysis}(a)). Of the 1,260 transitions with
positive state progress, 175 (13.9\%) receive verified credit. Of the
remaining 2,463 transitions, 267 (10.8\%) receive verified credit despite
nonpositive state progress
(Table~\ref{tab:state_verified_joint}).

A threshold on state progress alone would therefore miss some steps
that advance verification. An agent can introduce a promising
candidate answer before there is enough evidence to verify it. A later
agent can supply the missing evidence without revising that answer.

Figure~\ref{fig:credit_analysis}(b) shows that 49.4\% of failed trajectories
contain verified local progress, while 36.8\% of successful trajectories
contain semantic regression, such as invalidating established evidence or
degrading the candidate answer. Terminal outcomes thus obscure heterogeneous
local effects; full diagnostic definitions appear in
Appendix~\ref{app:process_analysis}.

Viewed together, these results show that state progress and
checklist verification capture complementary transition-level
information. State progress measures changes in estimated solution
quality, and checklist verification determines whether those
changes are supported by task-relevant evidence.

We next examined how these signals relate to the reasoning in individual
steps. We selected 80 transitions from 52 GSM-Hard questions, with 20
in each of the four groups defined by state progress (positive or
nonpositive) and checklist credit (positive or zero). Claude Sonnet 5.5
assessed each transition without seeing either score
(Appendix~\ref{app:semantic_assessment}).

Among steps with zero checklist credit, the evaluator judged that the
solution improved in 13 of 20 cases (65\%) with positive state progress
and in 4 of 20 (20\%) with nonpositive state progress. Among steps with
nonpositive state progress, 15 of 20 (75\%) with checklist credit
provided new support for a requirement, compared with 4 of 20 (20\%)
without credit. Across the two groups with positive checklist credit,
the evaluator found supporting evidence in 29 of 40 transitions (72.5\%).
These proportions describe the balanced sample. The four groups occur
at different frequencies in the full set of trajectories
(Table~\ref{tab:state_verified_joint}).

The examples in Table~\ref{tab:semantic_audit_examples} illustrate the
distinction. In one question, the agent derived the correct result for
the first time. State progress was positive, but the derivation received
no checklist credit. In another, an agent used code to verify an earlier
answer of \$155. The answer stayed the same, yet the independent check
earned checklist credit. Repeating the same arithmetic without adding
evidence earned neither form of credit.

\subsection{Checklist Verification Analysis}

\begin{figure}[t]
    \centering
    \includegraphics[width=\linewidth]{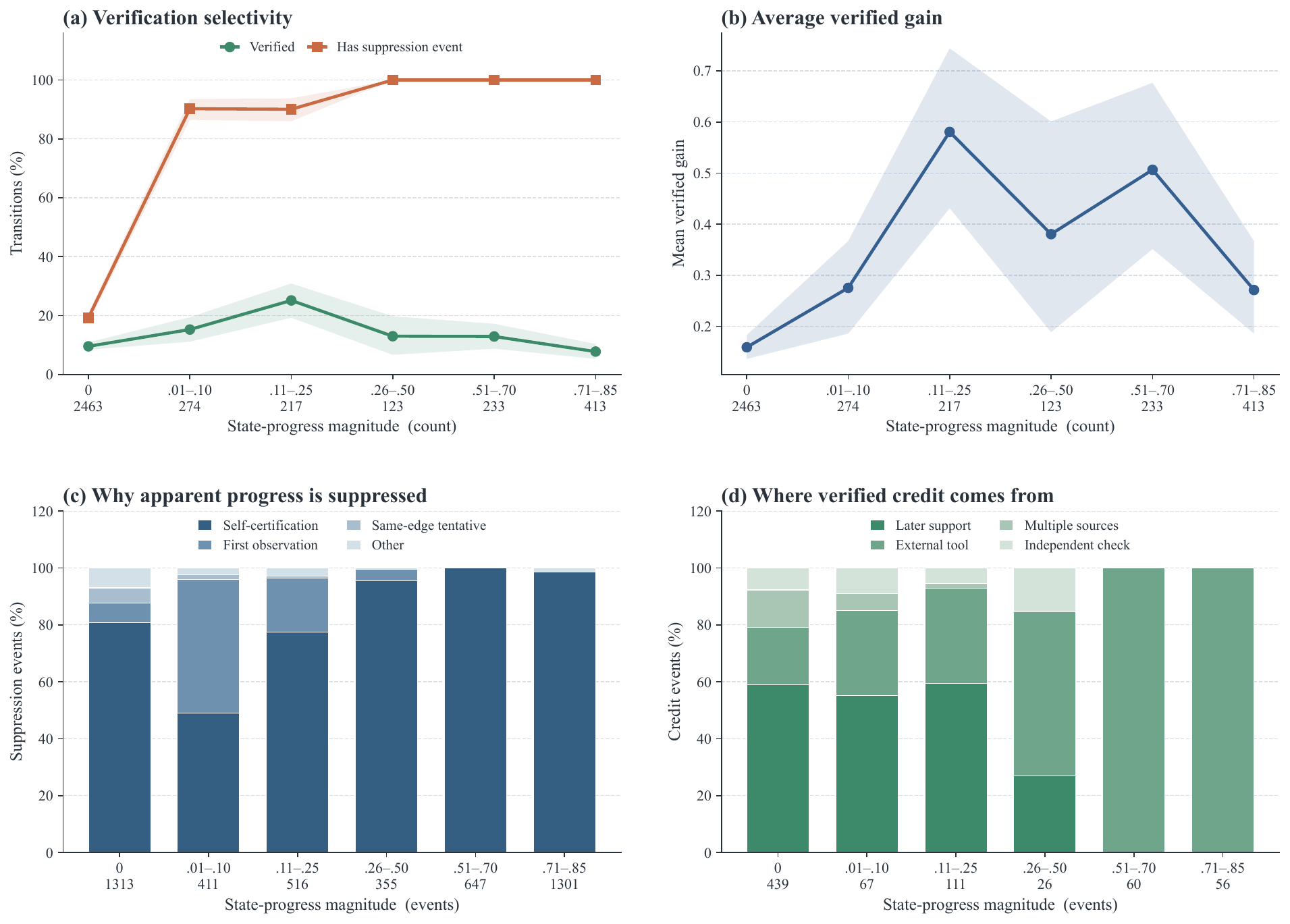}
    \caption{
    Process-level analysis of checklist verification.
    \textbf{(a)} Verification rate and suppression-event incidence
across different state-progress magnitudes.
    \textbf{(b)} Mean verified gain within each state-progress range.
    \textbf{(c)} Composition of suppression events triggered by the checklist.
    \textbf{(d)} Evidence sources that produce verified credit.
    Counts beneath the horizontal-axis bins indicate the number of
    transitions or events in the corresponding range. Confidence bands in
    (a)--(b) are obtained by resampling trajectories.
    }
    \label{fig:process_analysis}
\end{figure}

Panels (a) and (b) of Figure~\ref{fig:process_analysis} show how verification
rate, suppression-event incidence, and mean verified gain vary with
state-progress magnitude. Larger estimated state
improvements do not automatically yield more verified credit: the
checklist can suppress unsupported claims despite positive state
progress, while a later transition can verify earlier information
without a positive same-step quality change. Thus, verification is
not equivalent to thresholding the state-progress score.

Panels (c) and (d) of Figure~\ref{fig:process_analysis} show the composition
of suppression events and the sources of verified credit. Of 4,543 suppression
events, 86.5\% involve self-certification. Among 759 credit-producing
events, 48.6\% arise from later novel support and 36.4\% from trusted
external-tool results. The remaining events reflect support from multiple independent sources
(8.4\%) or an independent check at a later step (6.6\%). A single
transition can supply evidence for several requirements. We therefore
count evidence events here, whereas Figure~\ref{fig:credit_analysis}(a)
counts transitions. Together, the analyses show how the checklist
withholds credit from apparent progress and recognizes evidence that
matures over subsequent invocations. Additional event counts are
reported in Appendix~\ref{app:evidence_events}.

\paragraph{Qualitative Case Study.}
In the MMLU-Pro example in Appendix~\ref{app:case_study}, the Python
agent computes an annual amount of \$16.25 and a rate of 20.31\%.
Both values match option B. The calculation earns a verified gain of
$+2$ for satisfying the corresponding checklist requirements.

The Concluder retains both values
in its reasoning but selects option H, which lists \$16 and 20\%.
The Critic rechecks the calculation and endorses the same incorrect
choice. Neither step receives additional checklist credit.

Two failed file retrievals in the same trace also receive zero verified
gain. They add no evidence, whereas the final choice conflicts with the
calculation. The checklist preserves credit for the calculation even
though the final answer is wrong.

\section{Conclusion}

We introduced ProcEvo, a framework for self-evolving multi-agent
orchestration via process-guided attribution. One agent may derive an intermediate result and another may verify it several steps later. State progress captures improvements in the evolving solution,
while checklist verification credits the step that supplies the
supporting evidence. ProcEvo combines both signals with terminal
feedback to train the orchestrator.

ProcEvo achieves the highest mean accuracy on all three evaluation sets.
In a five-run ablation on GSM-Hard, adding both process signals raises
mean accuracy from 68.60\% to 77.20\%. ProcEvo retains most of this gain with \mbox{GPT-4.1-mini}
as the evidence evaluator, averaging 75.67\% over three runs. Future work may extend process attribution to long-horizon agentic settings.

\subsection*{AI Use Statement}

Generative AI tools were used to assist with research ideation, methodology
discussions, code implementation, debugging, literature summarization, and
manuscript preparation. AI tools were used to explore research directions, improve implementation
efficiency, and refine technical writing. All AI-assisted outputs, including generated code and
textual suggestions, were reviewed, modified, and validated by the authors.
The authors take full responsibility for the final content, methodology,
experimental results, and claims presented in this work.

\subsection*{Reproducibility Statement}

We provide sufficient methodological, experimental, and implementation details
to facilitate reproduction of ProcEvo. The main paper describes the
transition-level attribution framework and process-guided optimization
procedure, while the appendix provides detailed descriptions of the
evaluation protocol, benchmark construction, baseline configurations, model
and agent settings, and optimization hyperparameters. We report benchmark
results over five independent runs and provide the corresponding statistical
analysis and per-benchmark significance tests. The appendix further details
the state-quality estimation, progress calibration, checklist construction,
evidence extraction, and verified-progress computation used to generate
process supervision. All compared methods are evaluated on the same benchmark
instances with identical answer-scoring rules, and implementation details
necessary for reproducing the reported experiments are provided in the
supplementary materials. The ProcEvo source code and configuration files are publicly available at \url{https://github.com/LI-MAX72/ProcEvo}.

\subsection*{Ethics Statement}

We have reviewed and adhered to the ICLR Code of Ethics. This work does not
involve human-subject studies, the collection of personal or sensitive data,
or user profiling. Our experiments are conducted on established reasoning
benchmarks and pretrained language models, and focus on evaluating
multi-agent orchestration in controlled benchmark settings. As with other
LLM-based agent systems, the resulting orchestration policies may inherit
errors or biases from the underlying language models and should not be
interpreted as establishing safety or reliability for deployment in
high-stakes real-world applications. To the best of our knowledge, this work
does not introduce additional ethical concerns beyond those generally
associated with LLM-based agent systems.

\bibliography{iclr2027_conference}
\bibliographystyle{iclr2027_conference}

\appendix

\section{Experimental and Implementation Details}
\label{app:experimental_details}

\subsection{Evaluation Protocol}
\label{app:evaluation_protocol}

\paragraph{Benchmarks.}
\textbf{MMLU-Pro} contains ten-option questions across diverse
subjects and emphasizes robust multi-step reasoning~\citep{wang2024mmlupro}.
\textbf{GSM-Hard}, introduced with PAL, modifies numerical values in
GSM8K problems to stress arithmetic robustness~\citep{gao2023pal}.
\textbf{GPQA Main} contains expert-written graduate-level questions in
biology, physics, and chemistry~\citep{rein2024gpqa}.

We construct a fixed, multi-benchmark evaluation suite by randomly
sampling instances from the publicly released MMLU-Pro, GSM-Hard,
and GPQA Main benchmarks. The suite comprises 70, 100, and 100
instances from the respective benchmarks. For training, we sample
additional subsets of the same size from each benchmark.
We independently train the ProcEvo policy five times and evaluate
each trained policy on the fixed evaluation subsets.
All compared methods are evaluated on the same instances within
each benchmark under identical answer-scoring rules. We report
mean accuracy and standard deviation over five independent runs
per method to characterize run-to-run variation.

For MMLU-Pro and GPQA Main, a prediction is considered correct when
the selected answer choice matches the reference answer. For
GSM-Hard, we extract the final numerical answer from the generated
response and compare it with the reference solution.

We compared all training and evaluation examples within each benchmark.
The two splits shared neither source identifiers nor normalized question texts
(Table~\ref{tab:split_disjointness}).

\begin{table}[H]
\centering
\caption{Split sizes and complete-partition disjointness checks.}
\label{tab:split_disjointness}
\small
\setlength{\tabcolsep}{4pt}
\begin{tabular}{@{}lrrrr@{}}
\toprule
Benchmark & Train & Eval & Shared IDs & Shared question texts \\
\midrule
MMLU-Pro & 70 & 70 & 0 & 0 \\
GSM-Hard & 100 & 100 & 0 & 0 \\
GPQA Main & 100 & 100 & 0 & 0 \\
\bottomrule
\end{tabular}
\end{table}

\FloatBarrier

\subsection{Baseline Configurations}
\label{app:baseline_configurations}

We compare against methods representing direct reasoning, iterative
refinement, structured collaboration, and adaptive orchestration:
\begin{itemize}
\item \textbf{Single Agent} uses the underlying model without multi-agent
collaboration.
\item \textbf{Self-Refine} revises an initial solution using self-generated
feedback~\citep{madaan2023selfrefine}.
\item \textbf{MacNet} coordinates agents in a directed acyclic
network~\citep{qian2025macnet}.
\item \textbf{EvoAgent} evolves specialized agents into multi-agent
configurations~\citep{yuan2025evoagent}.
\item \textbf{Puppeteer} learns a centralized agent-selection policy via
reinforcement learning~\citep{dang2025evolving}.
\item \textbf{AOrchestra} creates and delegates to specialized sub-agents
at inference time~\citep{ruan2026aorchestra}.
\end{itemize}

Different orchestration frameworks rely on different agent structures,
prompts, execution procedures, and internal control mechanisms. We therefore
preserve the method-specific configurations of external baselines rather than
enforcing identical internal settings that may alter their original behavior.
Whenever available, we follow the corresponding implementation and recommended
configuration of each baseline. All methods use the same evaluation instances and answer-scoring rules;
the comparison measures end-to-end systems with their respective prompts,
agent pools, and calling patterns.

\subsection{Statistical Significance of Main Results}
\label{app:statistical_significance}

We compare ProcEvo with each baseline separately on each fixed benchmark
subset using two-sided Welch's $t$-tests over five independent runs per
method. The independent run, rather than an individual question or agent
transition, is the statistical unit. For MMLU-Pro, calculations use
accuracies reconstructed from integer numbers of correct answers among the
70 selected questions; GSM-Hard and GPQA Main each contain 100 selected
questions. The tests use sample variances from the same five independent runs
summarized in Table~\ref{tab:main_results}.
Table~\ref{tab:significance} provides all 18 comparisons, including those
that do not reach the 0.05 threshold. All $p$-values are unadjusted for
multiple comparisons. Given the small number of runs, these tests are
interpreted as supplementary evidence of run-to-run performance differences.

\begin{table}[H]
\centering
\caption{Two-sided Welch $t$-test $p$-values for ProcEvo versus each
baseline on each benchmark ($n=5$ runs per method). Bold values indicate
$p<0.05$.}
\label{tab:significance}
\small
\setlength{\tabcolsep}{4pt}
\begin{tabular}{lccc}
\toprule
Baseline & MMLU-Pro & GSM-Hard & GPQA Main \\
\midrule
Single Agent & \textbf{0.00019} & \textbf{\(<\)0.0001} & \textbf{0.0051} \\
Self-Refine & 0.4208 & \(<\)\textbf{0.0001} & \(<\)\textbf{0.0001} \\
MacNet & \(<\)\textbf{0.0001} & \textbf{0.000012} & \textbf{0.000064} \\
EvoAgent & \textbf{0.0063} & \(<\)\textbf{0.0001} & \(<\)\textbf{0.0001} \\
Puppeteer & 0.0550 & \(<\)\textbf{0.0001} & \textbf{0.0066} \\
AOrchestra & \textbf{0.0272} & \textbf{0.00067} & \textbf{0.000024} \\
\bottomrule
\end{tabular}
\end{table}
\FloatBarrier

\subsection{Statistical Significance of Ablation Results}
\label{app:ablation_significance}

We perform two-sided Welch's $t$-tests over five independent runs to
evaluate whether the performance differences between ProcEvo and its
ablated variants are statistically significant. Table~\ref{tab:ablation_p}
reports the corresponding $p$-values. All comparisons are significant
at $p<0.05$, indicating that both state-progress
estimation and checklist verification contribute to the final performance.

\begin{table}[h]
\centering
\caption{Statistical significance tests for ablation results on GSM-Hard.}
\label{tab:ablation_p}
\small
\begin{tabular}{lc}
\toprule
Comparison & $p$-value \\
\midrule
ProcEvo vs.\ w/o State Progress & 0.0347 \\
ProcEvo vs.\ w/o Checklist Verification & 0.00085 \\
ProcEvo vs.\ w/o Both Components & $3.0\times10^{-7}$ \\
\bottomrule
\end{tabular}
\end{table}

\subsection{Model and Agent Configuration}
\label{app:agent_configuration}

All executable agents in ProcEvo use GPT-4.1-mini as their underlying language
model. The agents differ only in their role instructions and available actions.
DeepSeek-V3.2~\citep{deepseekai2025deepseekv32} serves as the external
evaluator for checklist-based evidence extraction.

ProcEvo operates over a heterogeneous pool of specialized agents. At each
step, the learnable orchestrator selects an agent according to the current task
state rather than invoking the entire pool. Table~\ref{tab:agent_pool}
summarizes the agent pool used in our experiments.

\begin{table*}[t]
\centering
\caption{
Agent pool used by ProcEvo. Each agent is associated with a specialized
action and role instruction, while all executable agents share the same
GPT-4.1-mini backbone.
}
\small
\begin{tabular}{lll}
\toprule
\textbf{Agent} & \textbf{Action} & \textbf{Backbone} \\
\midrule
FileAgent       & \texttt{read\_file}      & GPT-4.1-mini \\
ArxivAgent      & \texttt{search\_arxiv}   & GPT-4.1-mini \\
BingAgent       & \texttt{search\_bing}    & GPT-4.1-mini \\
WebsiteAgent    & \texttt{access\_website} & GPT-4.1-mini \\
TerminatorAgent & \texttt{terminate}       & GPT-4.1-mini \\
PythonAgent     & \texttt{run\_python}     & GPT-4.1-mini \\
PlannerAgent    & \texttt{planning}        & GPT-4.1-mini \\
ReasoningAgent  & \texttt{reasoning}       & GPT-4.1-mini \\
CriticAgent     & \texttt{critique}        & GPT-4.1-mini \\
ReflectAgent    & \texttt{reflect}         & GPT-4.1-mini \\
QuestionAgent   & \texttt{question}        & GPT-4.1-mini \\
SummarizerAgent & \texttt{summarize}       & GPT-4.1-mini \\
ConcluderAgent  & \texttt{conclude}        & GPT-4.1-mini \\
ModifierAgent   & \texttt{modify}          & GPT-4.1-mini \\
\bottomrule
\end{tabular}

\label{tab:agent_pool}
\end{table*}

At each decision step, the orchestrator selects an agent
from a set of at most three active agents. The active set
may change during execution, and a trajectory can contain
up to six agent transitions. During policy optimization,
four candidate trajectories are sampled for each task. These limits control
the execution budget while allowing the policy to explore alternative
collaboration patterns.

\subsection{Optimization Details}
\label{app:optimization}

ProcEvo optimizes the centralized orchestration policy using Proximal Policy
Optimization (PPO)~\citep{schulman2017ppo} with Generalized Advantage
Estimation (GAE)~\citep{schulman2016gae}. Most optimization settings are
shared across benchmarks.
The learning rate and a small number of optimization coefficients are
adjusted slightly for individual benchmarks. Table~\ref{tab:optimization_config}
reports the representative configuration used in our experiments.

\begin{table}[H]
\centering
\caption{
Representative optimization configuration of ProcEvo. Learning rates and
a small number of optimization coefficients are adjusted slightly across
benchmarks, while the overall optimization procedure remains unchanged.
}
\small
\begin{tabular}{lc}
\toprule
\textbf{Hyperparameter} & \textbf{Value} \\
\midrule
Policy learning rate & $1.8\times10^{-4}$ \\
Value learning rate & $2.5\times10^{-4}$ \\
Discount factor $\gamma$ & 0.99 \\
GAE $\lambda$ & 0.95 \\
PPO clip ratio & 0.20 \\
PPO epochs & 8 \\
Mini-batch size & 64 \\
Trajectories per task & 4 \\
Entropy coefficient & 0.0034 \\
Maximum active agents & 3 \\
Maximum trajectory length & 6 \\
State-progress weight & 1.0 \\
State-progress deadband & 0.05 \\
Negative-progress coefficient & 0.20 \\
Best-state bonus weight & 0.06 \\
Best-state margin & 0.02 \\
Process reward weight & 0.05 \\
Positive process budget & 0.012 \\
Auxiliary process-advantage weight & 0.07 \\
Path-return weight & 0.70 \\
Terminal-score weight & 0.30 \\
Early-stop penalty coefficient & 0.22 \\
\bottomrule
\end{tabular}

\label{tab:optimization_config}
\end{table}

\subsection{State-Quality Estimation and Progress Calibration}
\label{app:state_quality}

ProcEvo estimates state progress by comparing the quality of the task states
before and after each agent invocation.
At step $t$, the task state $s_t$ contains the original task description
together with the accumulated execution history, including previous agent
actions and their intermediate results. The gold answer and terminal
correctness label are not included in the state representation.

We use Skywork-Reward-V2-Qwen3-8B as a frozen state-quality evaluator.
Given this context, it provides a scalar score $Q(s_t)$, normalized as
\begin{equation}
q_t = \tanh\!\left(\frac{Q(s_t)}{5}\right).
\end{equation}

For transition $(s_t,a_t,s_{t+1})$, the raw state difference is

\begin{equation}
\Delta_t^{\mathrm{raw}}
=
q_{t+1}-q_t.
\end{equation}

To reduce sensitivity to small fluctuations in the state-quality estimate,
we apply a deadband with threshold $\epsilon=0.05$:

\begin{equation}
\Delta_t =
\begin{cases}
0, & |\Delta_t^{\mathrm{raw}}| < \epsilon,\\
\Delta_t^{\mathrm{raw}}, & \text{otherwise}.
\end{cases}
\end{equation}

Positive and negative changes are treated asymmetrically. The local
state-progress signal is

\begin{equation}
p_t^{\mathrm{local}}
=
[\Delta_t]_+
-
\alpha[-\Delta_t]_+,
\end{equation}

where $[x]_+=\max(x,0)$ and $\alpha=0.20$. This down-weights temporary
state deterioration relative to positive progress.

ProcEvo further rewards transitions that move the execution beyond the best
state previously reached in the same trajectory. Let

\begin{equation}
q_{\leq t}^{*}
=
\max_{0\leq j\leq t} q_j.
\end{equation}

The full state-progress signal is

\begin{equation}
p_t
=
[\Delta_t]_+
-
\alpha[-\Delta_t]_+
+
\beta
\left[
q_{t+1}-q_{\leq t}^{*}-\delta
\right]_+,
\end{equation}

where $\beta=0.06$ controls the best-state bonus and $\delta=0.02$ is the
corresponding improvement margin. The components play different roles.
When $|\Delta_t^{\mathrm{raw}}|<\epsilon$, the two local-difference
terms contribute zero; the historical-best term is evaluated separately.
When $\Delta_t<0$, the local contribution is negative and scaled
by $\alpha$. When $\Delta_t>0$ but $q_{t+1}\leq q_{\leq t}^{*}+\delta$,
the transition may receive local improvement credit but no historical-best
bonus. The additional $\beta$ term is positive only when this margin is
exceeded.

This distinction matters when a trajectory first deteriorates and then
recovers: the recovery can improve on $s_t$ without surpassing the quality
reached before the deterioration. All comparisons use the evaluator's
state scores rather than the gold answer or the eventual terminal label.
The resulting state-progress signal is calibrated across candidate
trajectories and used for the process-guided advantage described in
Appendix~\ref{app:auxiliary_advantage}.

\subsection{Process Supervision and Reward Composition}
\label{app:reward_composition}

ProcEvo uses state progress and checklist verification to supervise the
same agent selection decisions. The two signals enter PPO through
complementary pathways. Checklist gains are scaled and limited by a
trajectory-level budget (Section~\ref{app:verified_credit}). The
calibrated checklist signal $\tilde g_t$ enters the step-level reward:
\begin{equation}
r_t=r_t^{\mathrm{out}}+\lambda_v\tilde g_t,
\end{equation}
where $r_t^{\mathrm{out}}$ contains terminal feedback and is zero at
non-terminal transitions. The representative checklist reward weight is
$\lambda_v=0.05$, and the positive checklist budget is $0.012$ per
trajectory. State progress instead supplies a calibrated advantage
signal, which is combined with the reward-derived advantage as described
in Appendix~\ref{app:auxiliary_advantage}.

Both pathways attach supervision to the decisions that produced the
observed transitions. Neither intermediate evaluator receives the gold
answer or terminal correctness label.

\subsection{State-Progress Advantage Calibration}
\label{app:auxiliary_advantage}

For each task, ProcEvo samples multiple candidate trajectories.
After an execution finishes, its local state-progress signal $p_t$
is calibrated using the relative performance of its trajectory.
For candidate trajectory $\tau_j$, the representative trajectory score is
\begin{equation}
S_j=0.70\sum_{k\in\tau_j}r_k^{\mathrm{step}}
+0.30r_j^{\mathrm{terminal}}
-0.10\frac{|\tau_j|}{L_{\max}},
\end{equation}
where $r_k^{\mathrm{step}}$ denotes the step-level reward used in the
trajectory score, $r_j^{\mathrm{terminal}}$ denotes its terminal score,
and $L_{\max}$ is the maximum trajectory length. Let $z_j$ denote the
relative standardized score of $S_j$ among the completed candidate
trajectories for the same task. State progress on that trajectory is
then gated by
\begin{equation}
\tilde p_t=\sigma(z_j)p_t,\qquad t\in\tau_j,
\label{eq:trajectory_progress_gate}
\end{equation}
where $\sigma$ is the sigmoid function. The gated state-progress
signal and the reward-derived GAE advantage are standardized within
the PPO batch before being combined. The representative coefficient
for the state-progress advantage is $0.07$. The same calibration and
optimization settings are used across component-ablation variants,
with each ablated process-supervision component disabled in its
corresponding pathway.

We further tested how the trajectory gate and the choice of evidence evaluator
affect GSM-Hard accuracy (Table~\ref{tab:gating_evaluator_ablation}).
Removing the gate reduced mean accuracy by 4.53 percentage points.
Replacing the evaluator with GPT-4.1-mini reduced it by 1.53 points.

\begin{table}[!htbp]
\centering
\caption{GSM-Hard gating and evidence-evaluator ablations. Accuracy on the fixed 100-question
validation set is reported as mean $\pm$ sample standard deviation over five runs for full
ProcEvo and three runs per ablation.}
\label{tab:gating_evaluator_ablation}
\small
\setlength{\tabcolsep}{4pt}
\begin{tabular}{@{}lr@{}}
\toprule
Configuration & Validation accuracy \\
\midrule
ProcEvo Full & \textbf{77.20 \(\pm\) 0.84\%} \\
Without trajectory gating & 72.67 \(\pm\) 1.53\% \\
Evidence evaluator with GPT-4.1-mini & 75.67 \(\pm\) 2.08\% \\
\bottomrule
\end{tabular}
\end{table}

\FloatBarrier

\section{Checklist Verification Details}
\label{app:checklist_details}

\subsection{Task Requirements and General Verification Criteria}
\label{app:checklist_structure}

ProcEvo separates \emph{what} a solution must satisfy from \emph{how} evidence
of progress is verified.

The checklist specifies the requirements to be satisfied for the
current task. ProcEvo uses a fixed template when the task does not
provide an explicit checklist. The general verification criteria specify
how evidence for those requirements is assessed before it earns process
credit. The verification rules remain the same across tasks.

The four general verification criteria are:

\begin{itemize}
    \item \textbf{Relevance}: whether the newly introduced information is
    directly related to the current task or checklist requirement;

    \item \textbf{Consistency}: whether the information is compatible with
    established evidence and does not violate known task constraints;

    \item \textbf{Support}: whether the information is supported by sufficient
    evidence, computation, tools, or independent verification rather than
    relying only on self-assertion;

    \item \textbf{Advancement}: whether the transition introduces new useful
    information or strengthens existing evidence toward solving the task,
    rather than merely repeating already established content.
\end{itemize}

\subsection{Task Checklist Construction}
\label{app:task_checklist}

The checklist is set once before trajectory execution using only the
task specification. It does not use the selected agent, agent identity,
gold answer, terminal correctness label, reward, or future trajectory
information.

If a task provides a checklist, requirement list, or evaluation rubric,
ProcEvo uses it directly. Otherwise, ProcEvo uses a fixed template with four requirements
and inserts the task specification. The checklist remains unchanged
during execution: agent outputs update the evidence for its requirements,
not the requirements themselves. Later candidate answers cannot redefine
what counts as success for the task.

Table~\ref{tab:task_checklist} shows the default template for
multiple-choice reasoning tasks such as MMLU-Pro. Its four items cover
answer content, task constraints, supporting evidence, and output format;
they are not separate LLM-generated reward scores.

\begin{table*}[t]
\centering
\caption{
Default checklist template for multiple-choice reasoning tasks.
The task description is inserted before trajectory execution.
}
\small
\setlength{\tabcolsep}{5pt}
\begin{tabularx}{\textwidth}{@{}ll>{\raggedright\arraybackslash}X@{}}
\toprule
\textbf{Item} & \textbf{Importance} & \textbf{Requirement} \\
\midrule
\texttt{task\_answer}
& Critical
& Produce a substantively correct answer to the given task. \\

\texttt{task\_constraints}
& Critical
& Respect every explicit condition, quantity, and constraint stated in the
task. \\

\texttt{answer\_support}
& Major
& Provide task-relevant evidence, computation, verification, or reasoning
that supports the candidate answer. \\

\texttt{output\_format}
& Major
& Select and clearly identify one of the answer choices supplied by the task. \\
\bottomrule
\end{tabularx}

\label{tab:task_checklist}
\end{table*}

\subsection{Transition-Level Evidence Extraction}
\label{app:evidence_extraction}

For each evaluated transition, an external process evaluator based on
DeepSeek-V3.2 extracts structured evidence from the task states before
and after the agent invocation. The extracted evidence is associated
with the task checklist and general verification criteria.

The evaluator receives the task specification and relevant execution
context without access to the gold answer or terminal correctness label.
It identifies newly introduced claims, candidate-answer changes, and
supporting information while distinguishing novel evidence from
repeated assertions.

The external LLM performs evidence extraction rather than direct reward
assignment. Evidence aggregation, maturity updates, and verified-progress
computation are handled by a deterministic reducer. Consequently,
checklist credit reflects changes in accumulated evidence rather than
the evaluator's direct assessment of an agent response.

\subsection{Evidence Maturity and Deterministic Reduction}
\label{app:evidence_maturity}

ProcEvo maintains an ordinal maturity state for checklist-relevant evidence:

\begin{equation}
\textsc{Tentative}
\;\rightarrow\;
\textsc{Supported}
\;\rightarrow\;
\textsc{Verified}.
\end{equation}

A newly introduced proposition is initially treated as tentative unless
qualifying supporting evidence is already available. Subsequent transitions
may provide additional evidence and increase its maturity.

A central rule is that agent-generated text cannot verify its own proposition
merely by repeating, reformulating, or reasserting it. Such self-certification
is explicitly suppressed. Verification requires additional qualifying
evidence, such as a trusted external-tool result, multiple independent sources,
or an independent later check. A first observation can therefore remain
TENTATIVE even if the proposing agent states its conclusion confidently.
Similarly, an additional assertion on the same transition does not by itself
constitute independent support. Subsequent evidence may promote an existing
proposition without introducing an entirely new answer.

The accumulated evidence can also expose a conflict with an earlier claim
or invalidate the currently supported candidate answer. Accordingly, the
semantic state need not improve monotonically; checklist-related maturity
may be revised when contradictory or corrective evidence appears. These
changes underlie the semantic-regression events analyzed in
Appendix~\ref{app:terminal_mismatch}.

This design separates observable state change from evidence-supported progress.
A transition may substantially modify the textual state while introducing
information that remains tentative or unsupported. Conversely, a later
transition may provide independent support that raises the maturity of
information introduced earlier. The positive potential difference used as
credit is computed only after these evidence updates have been reduced.

\subsection{Verified Progress Credit}
\label{app:verified_credit}

Following Eqs.~\ref{eq:checklist_potential}
and~\ref{eq:verified_progress}, let $m_{i,t}$ denote the maturity associated
with checklist item $c_i$ after step $t$, and let $w_i$ denote its importance.
In the verified-progress reducer, importance weights are $3$, $2$, and
$1$ for Critical, Major, and Minor requirements, respectively; maturity
values are $0$, $0.5$, and $1$ for TENTATIVE, SUPPORTED, and VERIFIED\@.
Only eligible requirements enter verified-progress credit: the
\texttt{task\_answer} item is excluded from the potential. Thus,
$\mathcal{I}_{\mathrm{credit}}$ indexes the remaining eligible checklist
items, and the accumulated potential is their weighted sum,
\begin{equation}
\Phi_t=\sum_{i\in\mathcal{I}_{\mathrm{credit}}}w_i m_{i,t}.
\end{equation}

The raw verified progress associated with transition
$(s_t,a_t,s_{t+1})$ is the positive increase in checklist potential,

\begin{equation}
g_t
=
[\Phi_{t+1}-\Phi_t]_+.
\end{equation}

Positive checklist credit arises only from a \emph{net} increase in the
maturity-weighted checklist potential. To see the distinction, suppose that
a transition strengthens the evidence for item $c_i$ without changing the
other items. Its potential change is
$w_i(m_{i,t+1}-m_{i,t})$, which can contribute positive $g_t$.
By contrast, merely repeating evidence that leaves all maturity states
unchanged yields $g_t=0$. If a transition strengthens one item but
simultaneously invalidates another, the signed changes are aggregated
\emph{before} applying $[\cdot]_+$, so the credit need not be positive.
This net-potential computation is applied after updating the maturity
of the eligible checklist items.

To bound the cumulative checklist contribution, let $u_t=\eta g_t$ denote the
uncalibrated checklist contribution, with $\eta=0.002$. The positive
budget is $B=0.012$ per trajectory. For trajectory $\tau$, the calibration
factor is

\begin{equation}
\gamma_\tau
=
\begin{cases}
\min\left(
1,
\dfrac{B}{\sum_j u_j}
\right),
& \sum_j u_j > 0, \\[6pt]
0,
& \text{otherwise},
\end{cases}
\end{equation}

and the calibrated checklist signal is

\begin{equation}
\tilde{g}_t
=
\gamma_\tau u_t.
\end{equation}

For $\sum_j u_j>0$, this calibration ensures
$\sum_t\tilde g_t=\min(\sum_j u_j,B)$. When no positive checklist
evidence is recorded, all calibrated checklist gains are zero. For a
trajectory that exceeds the budget, each positive contribution is scaled by
the same factor, preserving its share of that trajectory's checklist credit.
The budget is therefore applied to the sequence of transition gains rather
than to each LLM-extracted event independently.

\subsection{Transition-Attribution Procedure}
\label{app:attribution_procedure}

The attribution procedure links the state-based and checklist-based pathways
at the same agent transition. The sequence below summarizes the operations
described in Sections~\ref{sec:transition_attribution}
and~\ref{sec:process_optimization}; it introduces no additional supervision
source.
\pagebreak
\begin{enumerate}
    \item Use the task's explicit checklist or fill the fixed template
    with the task specification, then initialize its evidence state.
    \item Select an agent $a_t$ from $\pi_\theta(\cdot\mid s_t)$ and
    record the resulting state $s_{t+1}$.
    \item Compare the two state-quality estimates, apply the deadband, and
    compute $p_t$ using the local difference and historical-best term.
    \item Extract checklist-related transition evidence through the external
    LLM evaluation pathway, and reduce the available evidence into updated
    maturity states and potential $\Phi_{t+1}$.
    \item Attribute the resulting local credit to $a_t$. After trajectory
    execution, calibrate positive checklist gains against the trajectory
    budget and combine the available process signals with terminal feedback.
    \item Combine the reward-derived advantage with calibrated state-progress
    guidance to update the orchestrator with PPO; the evidence evaluator is
    not updated by this policy step.
\end{enumerate}

\section{Additional Process Analysis}
\label{app:process_analysis}

\subsection{Joint Distribution of State Progress and Verification}
\label{app:joint_distribution}

We provide the transition-level statistics underlying
Figure~\ref{fig:credit_analysis}(a). Across the analyzed ProcEvo execution
traces, we
observe 3,723 agent transitions. Among them, 1,260 transitions exhibit positive
state progress and 2,463 do not. Checklist verification assigns verified
progress to 442 transitions.

Table~\ref{tab:state_verified_joint} reports the joint distribution.

\begin{table}[H]
\centering
\caption{
Joint distribution of state-progress and checklist-verification signals in
the analyzed ProcEvo traces.
}
\small
\begin{tabular}{lcc}
\toprule
& \textbf{Verified} & \textbf{Unverified} \\
\midrule
Positive state progress
& 175
& 1,085 \\

No positive state progress
& 267
& 2,196 \\
\bottomrule
\end{tabular}

\label{tab:state_verified_joint}
\end{table}

Among transitions with positive state progress, $13.9\%$ receive verified
progress credit. Among transitions without positive same-step state progress,
$10.8\%$ nevertheless receive verified credit. These results show that
checklist verification is not equivalent to thresholding the magnitude of the
state-difference signal.

\subsection{Local Progress and Terminal Outcomes}
\label{app:terminal_mismatch}

We define semantic regression as a transition that degrades or revises
previously established semantic task state. Specifically, a transition is
flagged as a semantic regression when it causes a checklist requirement to
be downgraded, degrades the current candidate answer, introduces a new active
conflict, invalidates a previously active claim, or replaces or retracts the
current answer. A trajectory is considered to contain semantic regression if
at least one of its transitions satisfies this criterion.

At the trajectory level, $49.4\%$ of failed trajectories contain at least one
transition with verified local progress. Conversely, $36.8\%$ of successful
trajectories contain at least one transition exhibiting semantic regression.

These observations show that trajectory-level success and failure labels do
not uniquely determine the quality of individual transitions. Failed
executions can contain locally useful decisions, while successful executions
can contain locally regressive steps.

\subsection{Qualitative Case Study}
\label{app:case_study}

We present a representative MMLU-Pro execution trace involving
straight-line depreciation. A bicycle was purchased for \$80
and sold for \$15 after four years. The correct annual depreciation
is \$16.25, with an annual depreciation rate of approximately
20.3\%, corresponding to option B. Table~\ref{tab:case_study}
summarizes the execution.

\begin{table}[H]
\centering
\caption{
A representative failed trajectory with useful intermediate progress.
Verified gain denotes the raw positive checklist-potential increase
before reward calibration.
}
\label{tab:case_study}
\small
\setlength{\tabcolsep}{4pt}
\begin{tabularx}{\textwidth}
{@{}cl>{\raggedright\arraybackslash}Xc@{}}
\toprule
Step & Agent & Observed Transition & Verified Gain \\
\midrule

0 & Python
& Computes \$16.25 per year and 20.31\%, matching option B.
& $+2$ \\

1 & FileAgent
& File retrieval fails; no new task evidence.
& $0$ \\

2 & Concluder
& Retains the correct calculation but incorrectly selects
option H (\$16 per year, 20\%).
& $0$ \\

3 & FileAgent
& Repeated file retrieval fails; no new task evidence.
& $0$ \\

4 & Critic
& Rechecks the calculation but incorrectly endorses option H.
& $0$ \\

5 & Forced termination
& Execution ends with the incorrect candidate answer.
& $0$ \\

\bottomrule
\end{tabularx}
\end{table}

The Python agent obtains the correct numerical result and receives
positive verified credit. A subsequent Concluder selects option H
despite retaining the correct calculation, and the Critic fails
to correct this choice. The trajectory ultimately fails,
although its initial computation constitutes useful local progress.

In a GSM-Hard training trajectory (Table~\ref{tab:payphone_credit}), the
Reasoning agent computed the cost of a 36-minute call as
$16\times \$1 + 20\times \$0.20 = \$20$. This raised the estimated solution quality. The Critic then checked the rates and arithmetic independently,
moving \texttt{answer\_support} from \texttt{TENTATIVE} to \texttt{VERIFIED}
and earning checklist credit.

\begin{table}[!htbp]
\centering
\caption{Two successive transitions in the GSM-Hard payphone example (source question 880, path 2). Checklist reward is the logged contribution to the step reward. The dash indicates an unreported value.}
\label{tab:payphone_credit}
\small
\setlength{\tabcolsep}{4pt}
\begin{tabularx}{\linewidth}{@{}ll>{\raggedright\arraybackslash}Xrr@{}}
\toprule
Role & Step ID & Main contribution & Ungated $p_t$ & Checklist reward \\
\midrule
Reasoning & \texttt{57d8930b:16} & Computes the correct \$20 answer & +0.162 & 0 \\
Critic & \texttt{57d8930b:24} & Independently checks the two segments and arithmetic & --- & +0.00035 \\
\bottomrule
\end{tabularx}
\end{table}

\FloatBarrier

\subsection{Suppression and Credit Events}
\label{app:evidence_events}

Figure~\ref{fig:process_analysis} in the main text summarizes the
verification-selectivity and evidence-event analyses. We provide the
underlying event counts below.

We report the event-level statistics underlying
Figures~\ref{fig:process_analysis}(c)--(d). Across the analyzed run, the checklist reducer records 4,543 suppression
events. Of these, 3,930 ($86.5\%$) correspond to self-certification. The
remaining events mainly arise from first observations that remain tentative,
same-edge tentative evidence, and other consistency or evidence-scope
constraints.

We additionally observe 759 credit-producing evidence events. Among them,
369 ($48.6\%$) arise from later novel support, 276 ($36.4\%$) from trusted
external-tool results, 64 ($8.4\%$) from multiple independent sources, and
50 ($6.6\%$) from an independent later check.

A single transition may trigger multiple suppression or credit events.
Therefore, event-level counts need not equal the number of unique transitions.
\newpage
\subsection{Independent Semantic Assessment}
\label{app:semantic_assessment}

We selected 80 transitions from 52 GSM-Hard questions, with 20 in each
combination of positive or nonpositive state progress and positive or zero
checklist credit. For each transition, Claude Sonnet 5.5 assessed whether
the step improved the current solution and whether it supplied new support
for a task requirement. The evaluator had no access to ProcEvo's scores.
Table~\ref{tab:semantic_audit} reports the comparisons across groups.
Table~\ref{tab:semantic_audit_examples} illustrates the distinction with a
correct derivation, an independent check, and a repeated calculation.

\begin{table}[H]
\centering
\caption{External semantic assessment of 80 GSM-Hard transitions.}
\label{tab:semantic_audit}
\small
\setlength{\tabcolsep}{4pt}
\begin{tabularx}{\linewidth}{@{}>{\raggedright\arraybackslash}p{.43\linewidth}>{\raggedright\arraybackslash}X@{}}
\toprule
Condition & Independently assessed outcome \\
\midrule
Checklist Credit $=0$\newline State Progress $>0$ vs. $\leq 0$ & Material solution improvement: \textbf{13/20 (65\%) vs. 4/20 (20\%)} \\
State Progress $\leq 0$\newline Checklist Credit $>0$ vs. $=0$ & Eligible evidence advancement: \textbf{15/20 (75\%) vs. 4/20 (20\%)} \\
Positive Checklist Credit & Supported evidence advancement: \textbf{29/40 (72.5\%)} \\
\bottomrule
\end{tabularx}
\end{table}

\begin{table}[H]
\centering
\caption{Representative audited GSM-Hard transitions. Question IDs are zero-based source row indices.}
\label{tab:semantic_audit_examples}
\small
\setlength{\tabcolsep}{4pt}
\begin{tabularx}{\linewidth}{@{}rl>{\raggedright\arraybackslash}p{.22\linewidth}>{\raggedright\arraybackslash}X@{}}
\toprule
Question ID & Transition ID & Recorded signal & Independently checked behavior \\
\midrule
1 & \texttt{095b35e29b1cc900} & State +0.172, Credit 0 & First correct derivation of the requested result \\
570 & \texttt{3088c694e113ff1c} & State 0, Credit +0.0002 & First executable check of an earlier \$155 result \\
1276 & \texttt{f2fda4b3db7b2a19} & State 0, Credit 0 & Repeated arithmetic without new evidence \\
\bottomrule
\end{tabularx}
\end{table}

\end{document}